\documentclass[letterpaper]{article} 
\usepackage{aaai2027}  
\usepackage[hyphens]{url}  
\usepackage{graphicx} 
\usepackage{natbib}  
\usepackage{caption} 
\usepackage{algorithm}
\usepackage{algorithmic}

\usepackage{amsmath}
\usepackage{amssymb}
\usepackage{multirow}

\usepackage{newfloat}
\usepackage{listings}
\DeclareCaptionStyle{ruled}{labelfont=normalfont,labelsep=colon,strut=off} 
\floatstyle{ruled}
\newfloat{listing}{tb}{lst}{}
\floatname{listing}{Listing}

\usepackage{booktabs}
\usepackage{marvosym}

\newsavebox{\fullwidthtabbox}
\newcommand{\fullwidthtab}[2]{%
  \sbox{\fullwidthtabbox}{#2}%
  \setlength{\tabcolsep}{\dimexpr\tabcolsep+(\linewidth-\wd\fullwidthtabbox)/\numexpr2*#1\relax\relax}%
  \noindent#2}

\title{GeoTexGS: Geometry-Anchored Textured Gaussian Splatting \\for Cinematic Medical Visualization}
\author{
    Written by AAAI Press Staff\textsuperscript{\rm 1}\thanks{With help from the AAAI Publications Committee.}\\
    AAAI Style Contributions by Peter Patel Schneider,
    Sunil Issar,\\
    J. Scott Penberthy,
    George Ferguson,
    Hans Guesgen,
    Francisco Cruz\equalcontrib\corresponding,
    Marc Pujol-Gonzalez\equalcontrib\corresponding
}
\affiliations{
    \textsuperscript{\rm 1}Association for the Advancement of Artificial Intelligence\\

    1101 Pennsylvania Ave, NW Suite 300\\
    Washington, DC 20004 USA\\
    proceedings-questions@aaai.org
}

\title{GeoTexGS: Geometry-Anchored Textured Gaussian Splatting \\for Cinematic Medical Visualization}
\author {
    Difu Tan \equalcontrib,
    Chengkun Li \equalcontrib,
    Binzhu Xie,
    Yuqi Tong,
    Qi Dou,
    Shi Qiu\thanks{Corresponding author.}
}
\affiliations {
    Department of Computer Science and Engineering, The Chinese University of Hong Kong\\
    Institute of Medical Intelligence and XR, The Chinese University of Hong Kong\\
    difutan@link.cuhk.edu.hk, \{ckli, bzxie, yqtong, qdou, shiqiu\}@cse.cuhk.edu.hk
}

\begin{document}


\let\originalfnsymbol\fnsymbol
\renewcommand{\fnsymbol}[1]{%
  \ifnum\value{#1}=2\relax
    \Letter
  \else
    \originalfnsymbol{#1}%
  \fi
}
\maketitle
\let\fnsymbol\originalfnsymbol

\begin{abstract}
High-fidelity visualization of volumetric medical imaging is central to diagnosis and surgical planning, demanding renderings that preserve subtle anatomical cues and fine morphological patterns. However, existing 3D Gaussian Splatting (3DGS) methods for interactive medical visualization rely on low-capacity appearance parameterizations and struggle to preserve high-frequency details and sharp boundaries at clipping-induced cross-sections. In this paper, we propose GeoTexGS, a detail-preserving textured Gaussian splatting framework. Our approach explicitly models cross-sectional appearances and cut-boundary geometries using Tex-Primitives, i.e., 2D Gaussian disks equipped with learnable RGB and alpha-transparency maps. To refine high-frequency textures, we introduce a decoupled Geometric Anchoring strategy that transfers pretrained volumetric Gaussian geometry to planar Tex-Primitives, providing stable spatial support for texture learning. A Tex-Gaussian rasterizer samples the RGB and alpha maps in each primitive's local plane and combines the RGB residual with the spherical-harmonic base color. Plane-Aware Reconstruction with Selective Texture Adaptation further predicts clipping-conditioned geometric adjustments and updates only the textures of the most affected primitives, ensuring appearance consistency on newly exposed structures. Extensive experiments demonstrate consistent structural preservation across all five evaluated cinematic medical visualization scenes. Compared with the state-of-the-art method, it improves the PSNR from 36.63 to 38.10~dB and SSIM from 0.974 to 0.979, while reducing LPIPS from 0.063 to 0.048.
\end{abstract}    
\section{Introduction}
High-quality visualization of volumetric medical imaging is central to diagnosis, surgical planning, and medical education~\cite{zhang2011volume,arens2010survey}. 
Clinicians routinely explore 3D CT/MR volumes to understand spatial relationships among organs, vessels, and lesions, demanding high-fidelity renderings that preserve subtle anatomical cues, thin tissue interfaces, and fine morphological patterns under realistic lighting.
In practice, medical visualization systems shall be highly interactive~\cite{bruckner2008integrating,dai2013volume,xu2023interactive,tong2025ms2mesh}, enabling users to reveal internal structures, inspect cross-sections, and conduct exploratory analysis.
Achieving both cinematic fidelity and responsive interaction remains a persistent challenge in medical visualization~\cite{devkota2022deep,yuan2024precomputed,li2026label}.

Traditional cinematic volume rendering relies on physically based techniques such as ray tracing~\cite{parker2005interactive} or path tracing~\cite{lafortune1993bi}, delivering visually compelling results but suffering high computational costs, especially during dynamic interactions that alter visibility. Learning-based neural rendering methods reshape this landscape by offering real-time photorealistic rendering quality. These approaches range from implicit neural representations~\cite{mildenhall2021nerf,barron2021mip,muller2022instant,zhu2026cos3d} to 3D Gaussian Splatting (3DGS)~\cite{kerbl20233d,li2024extended,qiu2025creating,wu20244d,li2025gaussian}, which represents scenes using anisotropic Gaussian primitives for real-time and high-quality dynamic rendering. Notably, ClipGS~\cite{li2025clipgs} firstly integrates clipping-plane control into the 3DGS framework via learnable visibility truncation and plane-conditioned adjustments, enabling real-time interactive cinematic cutaway rendering for volumetric medical data. However, ClipGS relies on a low-capacity appearance parameterization based on spherical harmonics, which makes it struggle to preserve high-frequency details and sharp boundaries at clipping-induced cross-sections. Moreover, ClipGS addresses clipping-plane deformation by applying a shared MLP to all primitives, but this global parameter sharing limits expressive power and risks overfitting.
 
To address these challenges, we propose GeoTexGS, a detail-preserving textured Gaussian splatting framework for interactive medical visualization. Our core idea is to explicitly model cross-sectional appearance and cut-boundary geometry using Tex-Primitives, which are 2D Gaussian disks equipped with learnable RGB and alpha-transparency maps. Moreover, we introduce a plane-aware reconstruction strategy that smoothly compensates for geometry near the clipping boundary. Paired with Selective Texture Adaptation, our approach updates only the primitives most affected by the current clipping configuration, thereby concentrating texture adaptation on clipping-sensitive regions and preserving appearance on newly exposed structures. In summary, our contributions are:
\begin{itemize}
    \item We propose a Decoupled Geometric Anchoring strategy, which leverages Tex-Primitives to explicitly model high-frequency cross-sectional appearance while stabilizing texture learning through decoupled optimization.
    \item We introduce Plane-Aware Reconstruction with Selective Texture Adaptation to focus computational resources on the most deformed primitives, ensuring coherent visualization under continuous clipping.
    \item We perform extensive experiments showing consistent and significant improvements in rendering fidelity and structural preservation over dynamic 3DGS methods.
\end{itemize}

\section{Related Work} \label{sec:related_work}
\textbf{Medical Imaging and Anatomy Visualization.}\quad
Interactive volume visualization~\cite{zhang2011volume} is computationally demanding with ray tracing~\cite{parker2005interactive}, path tracing~\cite{lafortune1993bi}, or neural radiance fields~\cite{mildenhall2021nerf}. 3D Gaussian Splatting~\cite{kerbl20233d} enables real-time viewing of path-traced anatomy on consumer devices~\cite{niedermayr2024novel}. Other approaches use Gaussians for slice interpolation and segmentation~\cite{marzol2026medgs} or X-ray and tomographic reconstruction~\cite{cai2024radiative,r2_gaussian,yu2025x2}.
Multi-Layer Gaussian Splatting~\cite{kleinbeck2025multi} lets users toggle anatomical layers in VR, where cuts can expose unoptimized interior Gaussians, making boundary quality sensitive to local point density. iVR-GS~\cite{tang2025ivrgs} trains Gaussian representations with different transfer functions to support color, opacity, and lighting edits.
ClipGS~\cite{li2025clipgs} learns clipping-dependent cross-sectional appearance by conditioning Gaussian visibility and deformation on a movable clipping plane. Its spherical harmonics assign one color per Gaussian for each view, limiting fine detail within a footprint.\\
\textbf{Textured Gaussian Representations.}\quad
Textured-GS models~\cite{huang2024textured} spatially varying color and opacity within Gaussian footprints, while Texture-GS~\cite{xu2024texture} separates texture from geometry for appearance editing. HDGS~\cite{song2024hdgs} and Textured Gaussians~\cite{chao2025textured} use local texture representations to recover fine details.
Billboard Splatting~\cite{svitov2025billboard} learns textured planes, while 2D Gaussian Splatting~\cite{huang20242d} uses perspective-correct ray--splat intersections to locate samples on oriented disks. GSTex~\cite{rong2025gstex} attaches a texture to each disk, allowing appearance and geometry to be optimized separately. In medical cutaways, moving the clipping plane exposes different tissue patterns even at a fixed viewpoint. GeoTexGS anchors textured disks to pretrained volumetric Gaussians and selectively updates their textures according to plane-induced deformation.

\begin{figure*}[t]
\centering
\includegraphics[width=0.99\textwidth]{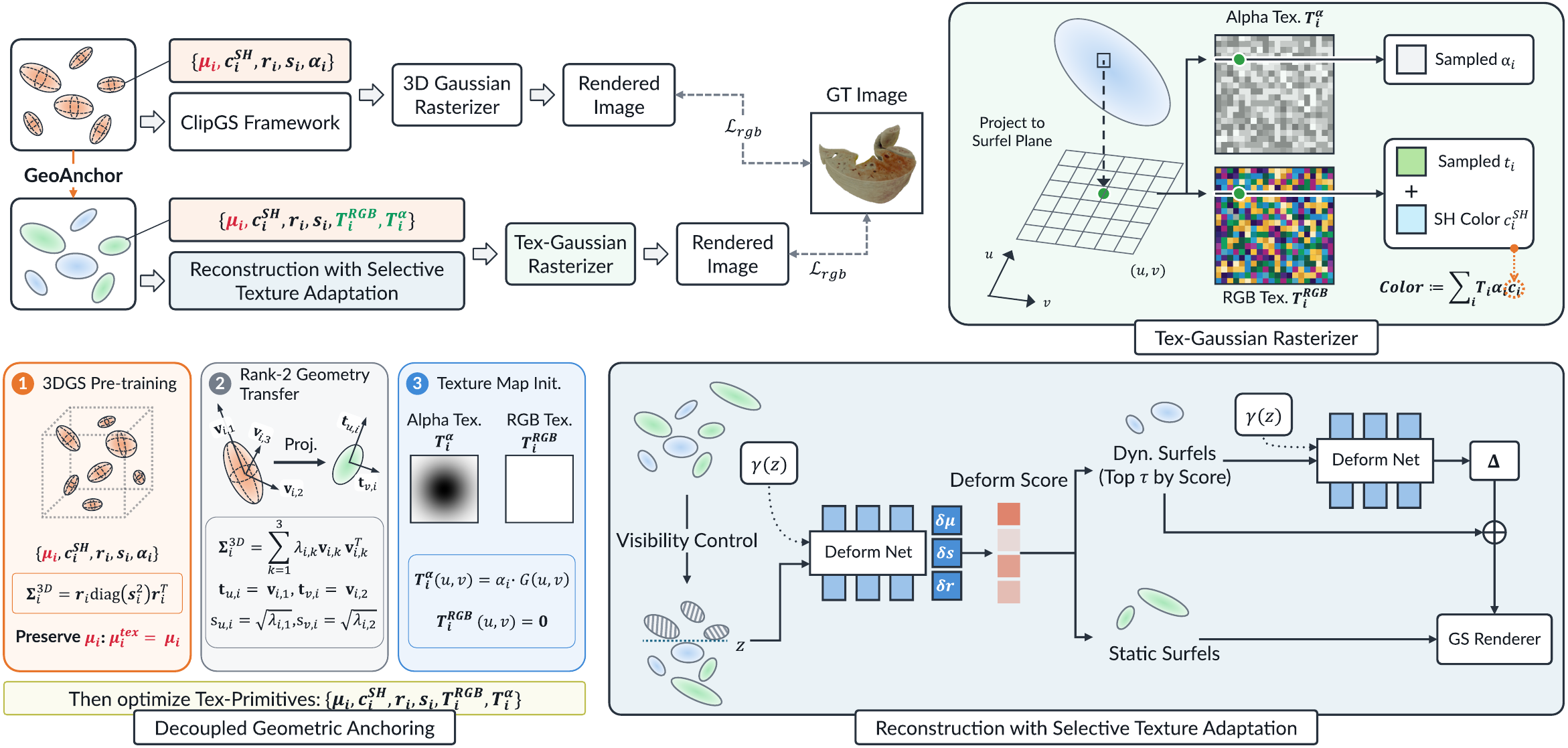}
\caption{Overview of the proposed GeoTexGS framework.
Top left: The overall training pipeline first pretrains the Gaussian geometry and then transfers it to Tex-Primitives, with both the pretraining and Tex-Primitive optimization stages supervised by the image reconstruction objective.
Bottom left: GeoAnchor performs 3DGS p retraining, rank-2 geometry transfer from volumetric Gaussians to planar surfels, and initialization of learnable RGB and alpha textures before optimizing the Tex-Primitives.
Top right: The Tex-Gaussian rasterizer projects each ray--surfel intersection onto the local surfel plane, samples the RGB and alpha textures, and combines the sampled RGB residual with the view-dependent SH color for compositing.
Bottom right: Plane-aware reconstruction predicts geometric offsets for visible surfels, ranks them by deformation magnitude, and selectively adapts the textures of the most affected dynamic surfels before rendering.}
\label{fig:overview}
\end{figure*}

\section{Method} \label{sec:method}
\subsection{Preliminaries}
\textbf{2D Gaussian Splatting (2DGS).}\quad
2DGS~\cite{huang20242d} represents a scene using a set of oriented planar Gaussian disks that tightly align with scene surfaces, providing improved geometric consistency compared with volumetric 3D Gaussians. Each primitive $i$ is
defined by a center $\boldsymbol{\mu}_i$, two orthogonal tangential directions
$(\mathbf{t}_{u,i},\mathbf{t}_{v,i})$ with anisotropic scales $(s_{u,i},s_{v,i})$, an opacity
$\alpha_i$, and view-dependent appearance represented by spherical-harmonic
coefficients $\mathbf{c}_i^{\mathrm{SH}}$. The surface normal is
$\mathbf{t}_{w,i}=\mathbf{t}_{u,i}\times\mathbf{t}_{v,i}$. A point on the disk is
parameterized in local coordinates $\mathbf{u}=(u,v)$ as
\begin{equation}
    \mathbf{P}_i(u,v)
    =
    \boldsymbol{\mu}_i
    +s_{u,i}u\mathbf{t}_{u,i}
    +s_{v,i}v\mathbf{t}_{v,i}.
\end{equation}
The 2D Gaussian density is evaluated in the tangent plane as
\begin{equation}
    \mathcal{G}_i(u,v)=\exp\left(-\frac{u^2+v^2}{2}\right).
\end{equation}
2D Gaussian Splatting renders each primitive by computing a perspective-correct
ray--splat intersection~\cite{sigg2006gpu}. For each pixel, the camera ray is
mapped onto the splat's local $(u,v)$ plane to evaluate the Gaussian weight.
The resulting opacity-weighted color is then accumulated through front-to-back
alpha compositing in a tile-based rasterization pipeline.\looseness=-1\\
\textbf{Task Formulation.}\quad
Given a training set
$\mathcal{D}=\{(I_n,\mathcal{C}_n,z_n)\}_{n=1}^{N}$, each $I_n$ is a target
image rendered from camera $\mathcal{C}_n$ at clipping-plane offset $z_n$.
Using the planar primitives and compositing rule defined above, our goal is to
learn parameters $\Theta$ of a rendering function
$\hat I_n=\mathcal{F}_{\Theta}(\mathcal{C}_n,z_n)$ that reproduces the target images
and generalizes to novel camera views and clipping-plane positions. Following
the ClipGS setting, the clipping plane translates along a
fixed normal and is therefore fully specified by the scalar offset $z$.

\subsection{Framework Overview}
We propose GeoTexGS, a clipping-aware textured Gaussian framework for cinematic medical visualization. As illustrated in
Figure~\ref{fig:overview}, our framework follows a three-stage pipeline:
GeoAnchor initializes planar Tex-Primitives from pretrained Gaussian geometry,
Tex-Gaussian Rasterization renders spatially varying RGB and alpha textures,
and Plane-Aware Reconstruction with Selective Texture Adaptation adjusts
clipping-sensitive primitives as the clipping plane moves.\\
\textbf{Decoupled Geometric Anchoring.}\quad
Standard Gaussian primitives encode appearance with a single set of
spherical-harmonic coefficients and therefore have limited capacity to represent
spatially varying details within each projected footprint. To increase local
appearance capacity, we define each Tex-Primitive as
\begin{equation}
    \mathcal{G}_i^{\mathrm{tex}}
    =
    \left(
    \boldsymbol{\mu}_i,\mathbf{s}_i,\mathbf{r}_i,
    \mathbf{c}_i^{\mathrm{SH}},
    \mathbf{T}_i^{\mathrm{RGB}},\mathbf{T}_i^\alpha
    \right),
\end{equation}
where $\boldsymbol{\mu}_i$, $\mathbf{s}_i$, and $\mathbf{r}_i$ denote the center,
planar scale, and rotation, respectively. The SH coefficients $\mathbf{c}_i^{\mathrm{SH}}$
parameterize the base view-dependent color $\mathbf{c}_i^{\mathrm{SH}}(\mathbf{d})$, while
$\mathbf{T}_i^{\mathrm{RGB}}\in\mathbb{R}^{S\times S\times 3}$ and
$\mathbf{T}_i^\alpha\in\mathbb{R}^{S\times S}$ are learnable RGB and alpha
texture maps at resolution $S$.

Directly optimizing geometry and explicit textures from scratch can destabilize
the spatial support on which the textures are learned. We therefore introduce
Decoupled Geometric Anchoring, which first obtains a reliable volumetric
Gaussian representation and then transfers its geometry to planar
Tex-Primitives. For a pretrained 3D Gaussian with covariance
$\boldsymbol{\Sigma}_i^{3D}$, let $(\lambda_{i,k},\mathbf{v}_{i,k})$ denote its
eigenpairs, ordered such that $\lambda_{i,1}\geq\lambda_{i,2}\geq\lambda_{i,3}$.
We retain the two dominant eigenvectors as the tangent directions,
$\mathbf{t}_{u,i}=\mathbf{v}_{i,1}$ and
$\mathbf{t}_{v,i}=\mathbf{v}_{i,2}$, with planar scales
$s_{u,i}=\sqrt{\lambda_{i,1}}$ and
$s_{v,i}=\sqrt{\lambda_{i,2}}$. The transferred planar scale is
$\mathbf{s}_i=(s_{u,i},s_{v,i})$, and $\mathbf{r}_i$ denotes the rotation
parameter corresponding to the local frame
$[\mathbf{t}_{u,i},\mathbf{t}_{v,i},\mathbf{t}_{w,i}]$, where
$\mathbf{t}_{w,i}=\mathbf{t}_{u,i}\times\mathbf{t}_{v,i}$. The primitive center and SH
coefficients are transferred from the pretrained representation. We initialize
the alpha texture as $\mathbf{T}_i^\alpha(u,v)=\alpha_i\mathcal{G}_i(u,v)$
and the RGB texture as the zero residual $\mathbf{T}_i^{\mathrm{RGB}}(u,v)=\mathbf{0}$.
The alpha initialization preserves the original Gaussian footprint while allowing
later plane-conditioned texture adaptation. The zero RGB residual preserves
the pretrained SH appearance while allowing the texture map to gradually learn
high-frequency appearance details. Together, these choices anchor texture
learning to an already reconstructed geometry and provide the base
Tex-Primitives used by the subsequent rasterization and adaptation stages.\looseness=-1\\
\textbf{Tex-Gaussian Rasterization.}\quad
For a pixel $\mathbf{x}$, we use the perspective-correct ray--splat
intersection described above to obtain the local texture
coordinate $\mathbf{u}_i(\mathbf{x})=(u_i,v_i)$ on Tex-Primitive $i$. The RGB
and alpha values are sampled by bilinear interpolation~\cite{smith1981bilinear}:
\begin{equation}
\begin{aligned}
    \tilde{\mathbf{t}}_i(\mathbf{x})
    &=\mathrm{Bilinear}\left(\mathbf{T}_i^{\mathrm{RGB}};\mathbf{u}_i(\mathbf{x})\right),\\
    \tilde{\alpha}_i(\mathbf{x})
    &=\mathrm{Bilinear}\left(\mathbf{T}_i^\alpha;\mathbf{u}_i(\mathbf{x})\right).
\end{aligned}
\end{equation}
We combine the smooth, view-dependent SH component and spatially varying texture
residual as $\tilde{\mathbf{c}}_i(\mathbf{x})=
\mathbf{c}_i^{\mathrm{SH}}(\mathbf{d}_i)+\tilde{\mathbf{t}}_i(\mathbf{x})$,
where $\mathbf{d}_i$ denotes the viewing direction.
Following ClipGS~\cite{li2025clipgs}, a plane-conditioned visibility mask
$\mathcal{M}_i(z)\in\{0,1\}$ removes primitives outside the current clipping
configuration, giving the final opacity $\tilde{a}_i(\mathbf{x},z)=
\mathcal{M}_i(z)\tilde{\alpha}_i(\mathbf{x})$.
Invisible primitives therefore contribute zero opacity. The remaining
depth-sorted Tex-Primitives are accumulated using the front-to-back compositing
rule defined above, yielding the rendered image $\hat I$.\\
\textbf{Plane-Aware Reconstruction with Selective Texture Adaptation.}\quad
The preceding stages provide a base set of Tex-Primitives with anchored geometry
and spatially varying appearance. Interactive clipping introduces an additional
challenge: as the clipping plane moves, visibility and local geometry change
around newly exposed anatomy, which can cause appearance discontinuities. We
therefore condition the reconstruction on the plane offset $z$ and selectively
adapt the textures of the primitives most affected by the current clipping
configuration. For the current plane position, the visibility mask defined by the Tex-Gaussian
rasterizer gives the visible set
$\mathcal{V}(z)=\{i\mid\mathcal{M}_i(z)=1\}$. For each visible Tex-Primitive, a
lightweight geometry network predicts plane-conditioned offsets:\looseness=-1
\begin{equation}
    \left(
    \Delta\boldsymbol{\mu}_i,
    \Delta\mathbf{s}_i,
    \Delta\mathbf{r}_i
    \right)
    =
    \mathrm{MLP}_{\mathrm{geo}}
    \left(
    \gamma(\boldsymbol{\mu}_i),
    \gamma(z)
    \right), i\in\mathcal{V}(z),
\end{equation}
where $\gamma(\cdot)$ denotes positional encoding. We reconstruct the geometry as
$\hat{\boldsymbol{\mu}}_i=\boldsymbol{\mu}_i+\Delta\boldsymbol{\mu}_i$,
$\hat{\mathbf{s}}_i=\mathbf{s}_i+\Delta\mathbf{s}_i$, and
$\hat{\mathbf{r}}_i=\mathbf{r}_i\oplus\Delta\mathbf{r}_i$, where $\oplus$
denotes an update under the adopted rotation parameterization. These offsets
provide a continuous, plane-conditioned adjustment of the visible geometry.

Since all Tex-Primitives are anchored to a common pretrained geometry, the plane-conditioned offsets quantify the deviation required to adapt each primitive from its stable base configuration under the current clipping plane. Primitives near clipping-induced visibility changes generally require larger
geometric adjustments, making the offset magnitude an effective indicator of
clipping sensitivity:
\begin{equation}
\label{eq:deform_score}
    \rho_i
    =
    \lambda_{\boldsymbol{\mu}}
    \left\|\Delta\boldsymbol{\mu}_i\right\|_2
    +
    \lambda_{\mathbf{r}}
    \left\|\Delta\mathbf{r}_i\right\|_2
    +
    \lambda_{\mathbf{s}}
    \left\|\Delta\mathbf{s}_i\right\|_2,
\end{equation}
where $\lambda_{\boldsymbol{\mu}}$, $\lambda_{\mathbf{r}}$, and
$\lambda_{\mathbf{s}}$ balance translation, rotation, and scale. We select the
top $\tau$ fraction of $\mathcal{V}(z)$ according to $\rho_i$ as the dynamic
subset $\mathcal{V}_{\mathrm{dyn}}(z)$ and define the remaining static subset as
$\mathcal{V}_{\mathrm{sta}}(z)=\mathcal{V}(z)\setminus
\mathcal{V}_{\mathrm{dyn}}(z)$.
The hard top-$\tau$ ranking is used only to route texture updates. Its selection
indices are treated as non-differentiable, while gradients continue to propagate
through the reconstructed geometry and selected texture corrections.

For each $i\in\mathcal{V}_{\mathrm{dyn}}(z)$, a shared texture network predicts
additive RGB and alpha
texture offsets:
\begin{equation}
    \left(
    \Delta\mathbf{T}_i^{\mathrm{RGB}},
    \Delta\mathbf{T}_i^\alpha
    \right)
    =
    \mathrm{MLP}_{\mathrm{tex}}
    \left(
    \gamma(\boldsymbol{\mu}_i),
    \gamma(z)
    \right).
\end{equation}
For each $i\in\mathcal{V}_{\mathrm{dyn}}(z)$, the adapted textures are
\begin{equation}
\begin{aligned}
    \hat{\mathbf{T}}_i^{\mathrm{RGB}}
    &=\mathbf{T}_i^{\mathrm{RGB}}+\Delta\mathbf{T}_i^{\mathrm{RGB}},\\
    \hat{\mathbf{T}}_i^\alpha
    &=\mathbf{T}_i^\alpha+\Delta\mathbf{T}_i^\alpha,
\end{aligned}
\end{equation}
while the textures of primitives in $\mathcal{V}_{\mathrm{sta}}(z)$ remain
unchanged. Finally,
the reconstructed visible primitives, using adapted textures for
$\mathcal{V}_{\mathrm{dyn}}(z)$ and base textures for
$\mathcal{V}_{\mathrm{sta}}(z)$, are rendered by the
Tex-Gaussian rasterizer described above. The global geometric
adjustment reduces discontinuities caused by plane-dependent visibility changes,
while selective texture adaptation concentrates appearance corrections on the
most affected regions and avoids unnecessary texture updates elsewhere.\looseness=-1\\
\textbf{Optimization and Inference.}\quad
Training follows the progressive construction described above. We first obtain
the pretrained volumetric Gaussian representation used by GeoAnchor and transfer
it to the base Tex-Primitives. The RGB and alpha textures are then learned
through the Tex-Gaussian rasterizer, after which the plane-aware geometry and
texture networks are introduced for clipping-conditioned reconstruction.
Following ClipGS~\cite{li2025clipgs}, we optimize the trainable Tex-Primitive
parameters and plane-aware networks using a photometric objective that combines
a pixel-wise $\mathcal{L}_1$ term and structural dissimilarity:
\begin{equation}
\label{eq:loss}
\begin{aligned}
    \mathcal{L}
    ={}&
    (1-\lambda_{\mathrm{SSIM}})
    \left\|I_n-\hat I_n\right\|_1 \\
    &+
    \lambda_{\mathrm{SSIM}}
    \mathcal{L}_{\mathrm{D\text{-}SSIM}}
    \left(I_n,\hat I_n\right),
    \end{aligned}
\end{equation}
where $\lambda_{\mathrm{SSIM}}$ balances pixel-level color fidelity and
perceptual structure.
At inference, the ground-truth image and reconstruction loss are not required.
Given a camera $\mathcal{C}$ and clipping-plane offset $z$, GeoTexGS performs
visibility control, plane-aware geometric reconstruction, selective texture
adaptation, and Tex-Gaussian rasterization to produce the final cutaway image in
a single forward pass.

\section{Experiments}
\label{sec:experiments}
\begin{table*}[t]
\caption{Quantitative comparison on the five-scene medical dataset following the ClipGS benchmarking protocol. 
We report PSNR (P), SSIM (S) and LPIPS (L) for each scene. 
}
\centering
\fullwidthtab{16}{%
\begin{tabular}{l *{5}{ccc}}
\toprule
\multirow{2}{*}{Method} & \multicolumn{3}{c}{Liver \& Kidney} & 
\multicolumn{3}{c}{Head} & 
\multicolumn{3}{c}{Lower Limb} & 
\multicolumn{3}{c}{Skull} & 
\multicolumn{3}{c}{Thorax} \\
\cmidrule(lr){2-4} \cmidrule(lr){5-7} \cmidrule(lr){8-10} 
\cmidrule(lr){11-13} \cmidrule(lr){14-16}
& P$\uparrow$ & S$\uparrow$ & L$\downarrow$ &
P$\uparrow$ & S$\uparrow$ & L$\downarrow$ &
P$\uparrow$ & S$\uparrow$ & L$\downarrow$ &
P$\uparrow$ & S$\uparrow$ & L$\downarrow$ &
P$\uparrow$ & S$\uparrow$ & L$\downarrow$ \\
\midrule

HexPlane &
29.68 & .927 & .119 &
32.73 & .956 & .087 &
32.69 & .947 & .090 &
31.69 & .956 & .119 &
32.39 & .925 & .129 \\

GauFRe &
33.54 & .956 & .081 &
35.42 & .964 & .056 &
36.54 & .976 & .053 &
32.89 & .977 & \underline{.059} &
35.20 & .964 & \underline{.079} \\

N-DG &
30.33 & .881 & .118 &
31.13 & .949 & .084 &
33.95 & .957 & .085 &
31.07 & .953 & .088 &
33.14 & .944 & .103 \\

4D-GS &
35.43 & .959 & .082 &
36.28 & .973 & .076 &
37.75 & .974 & .061 &
33.15 & .972 & .076 &
35.75 & .957 & .101 \\

ClipGS &
\underline{35.74} & \underline{.963} & \underline{.072} &
\underline{38.95} & \underline{.986} & \underline{.050} &
\underline{38.19} & \underline{.979} & \underline{.052} &
\underline{34.19} & \underline{.978} & .060 &
\underline{36.10} & \underline{.965} & .082 \\

\textbf{Ours} &
\textbf{37.82} & \textbf{.972} & \textbf{.052} &
\textbf{39.02} & \textbf{.989} & \textbf{.037} &
\textbf{39.29} & \textbf{.983} & \textbf{.040} &
\textbf{37.07} & \textbf{.982} & \textbf{.049} &
\textbf{37.30} & \textbf{.971} & \textbf{.063} \\

\bottomrule
\end{tabular}}

\label{tab:quantitative}
\end{table*}
\begin{figure*}[h]
\centering
\includegraphics[width=0.99\textwidth]{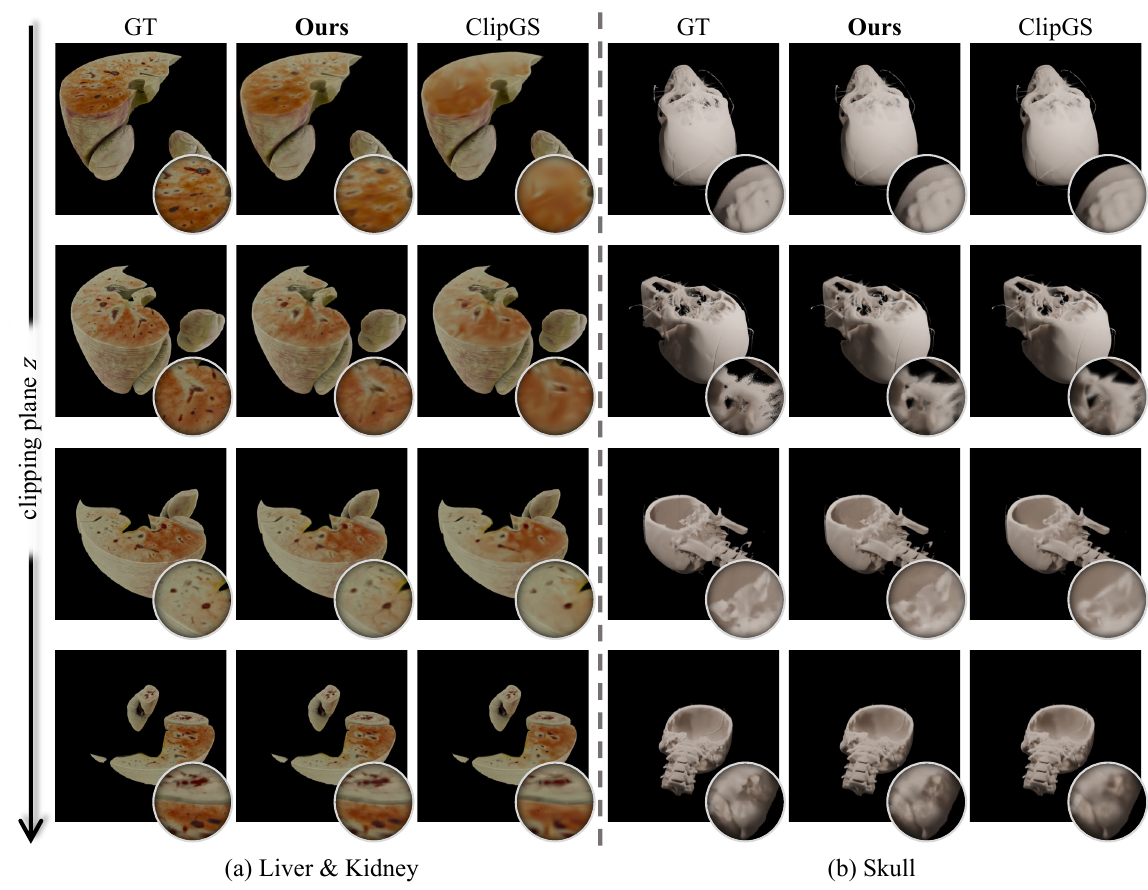}
\caption{Qualitative comparison between GeoTexGS and ClipGS on representative medical cutaway scenes under varying clipping-plane positions. Rows correspond to progressively changing clipping-plane positions, as indicated by the arrow. Results are shown for (a) \textit{Liver \& Kidney} and (b) \textit{Skull}, with zoomed-in regions highlighting fine anatomical textures and cut-boundary structures. Compared with ClipGS, GeoTexGS better preserves high-frequency details, produces sharper and more faithful clipping boundaries, and consistently yields renderings closer to the ground truth (GT).}
\label{fig:qualitative}
\end{figure*}
\subsection{Experiment Settings}
\textbf{Datasets.}\quad We evaluate GeoTexGS on the cinematic medical visualization benchmark introduced by ClipGS~\cite{li2025clipgs}. The benchmark contains five volumetric scenes, namely \textit{Liver \& Kidney}, \textit{Head}, \textit{Lower Limb}, \textit{Skull}, and \textit{Thorax}, collected from the Visible Human Project~\cite{662875} and the Chinese Visible Human Project~\cite{zhang2006chinese}. Each scene is rendered under a fixed transfer function and lighting configuration, while the camera viewpoint and clipping-plane position vary across samples. We follow the original ClipGS protocol and use the same training data, evaluation views, and clipping trajectories for all comparisons.\\
\textbf{Baselines and metrics.}\quad As our task introduces an additional dynamic dimension through the clipping plane, we compare against state-of-the-art 4D/dynamic scene methods, including ClipGS~\cite{li2025clipgs},  HexPlane~\cite{cao2023hexplane}, GauFRe~\cite{liang2025gaufre}, N-DG~\cite{diolatzis2024n}, and 4D-GS~\cite{wu20244d} following the ClipGS benchmarking setting and using the same evaluation views and clipping trajectories. We report the Peak Signal-to-Noise Ratio (PSNR), Structural Similarity Index Measure (SSIM) and Learned Perceptual Image Patch Similarity (LPIPS) for image quality. To evaluate temporal consistency under continuous clipping-plane motion,
we measure the discrepancy between consecutive-frame differences in the rendered and ground-truth sequences
using a temporal error metric defined as
\begin{equation}
    E_{\mathrm{temp}} =
    \operatorname{Mean}_{t,p}
    \left|
    \Delta \hat{I}_t(p) - \Delta I_t(p)
    \right|,
    \label{eq:temporal_error}
\end{equation}
where $\Delta I_t = I_t - I_{t-1}$ and
$\Delta \hat{I}_t = \hat{I}_t - \hat{I}_{t-1}$
denote the changes between consecutive ground-truth and reconstructed frames, respectively. The mean is computed over all pixels and consecutive frame pairs in the test sequence. This metric measures the discrepancy between the temporal changes of the reconstructed and ground-truth sequences, penalizing undesired flickering while accounting for legitimate appearance changes caused by clipping-plane motion. Lower values indicate better temporal consistency. \\
\textbf{Implementation details.}\quad Both plane-aware MLPs contain $6$ hidden layers of width $256$, and the positional encoding uses $10$ frequency bands. We set $\lambda_{\mathrm{SSIM}}=0.2$ for the structural similarity term in
Eq.~\ref{eq:loss}. For the deformation score in Eq.~\ref{eq:deform_score}, we use $\lambda_{\boldsymbol{\mu}}=1$ and $\lambda_{\mathbf{r}}=\lambda_{\mathbf{s}}=0.5$. The RGB and alpha texture
maps have a resolution of $16\times16$. The shared $\mathrm{MLP}_{\mathrm{tex}}$ directly predicts $S\times S\times3$ RGB offsets and $S\times S$ alpha offsets for each selected primitive. 
We use a hard selection ratio of $\tau=0.2$ and stop gradients through the ranking indices; only primitives in $\mathcal{V}_{\mathrm{dyn}}(z)$ receive texture offsets.  We first pretrain the 3DGS representation for $20{,}000$ iterations and subsequently optimize GeoTexGS for an additional $50{,}000$ iterations using the Adam optimizer. Training is conducted on a single NVIDIA RTX 3090 GPU.

\begin{table}[t]
\centering
\caption{Ablation study. Performance of the full model versus variants lacking Tex-Primitives, Geometric Anchoring, or the plane-aware MLPs.}
\fullwidthtab{4}{%
\begin{tabular}{l  |c c c}
    \toprule
    Method &
    PSNR$\uparrow$ & SSIM$\uparrow$ & LPIPS$\downarrow$ \\

    \midrule
    w/o Tex-Primitives &
    36.730 &  0.978 & 0.063 \\

    w/o GeoAnchor &
    35.428 & 0.973 & 0.060 \\
    
    w/o $\mathrm{MLP}_{geo}$ &
    33.131 & 0.967 & 0.063 \\

    w/o $\mathrm{MLP}_{tex}$ &
    37.915 & 0.978 & 0.048 \\

    \midrule
    Full &
    38.101 & 0.979 & 0.048 \\
    \bottomrule
\end{tabular}}
\label{tab:ablation}
\end{table}

\subsection{Quantitative and Qualitative Results}
\textbf{Quantitative results.}\quad
Table~\ref{tab:quantitative} reports the quantitative comparison on all five medical scenes. GeoTexGS achieves the best PSNR, SSIM, and LPIPS on every evaluated scene, demonstrating consistent improvements over both general dynamic rendering methods and the clipping-specific ClipGS baseline. Compared with ClipGS, GeoTexGS improves the five-scene average PSNR from $36.63$ to $38.10$ dB and SSIM from $0.974$ to $0.979$, while reducing LPIPS from $0.063$ to $0.048$. The largest PSNR gains are observed on Skull ($+2.88$ dB) and Liver \& Kidney ($+2.08$ dB), where the qualitative results also exhibit sharper internal structures and cut boundaries. These results show that conventional dynamic representations are insufficient for accurately modeling the high-frequency appearance changes introduced by clipping. In contrast, GeoTexGS explicitly represents spatially varying color and transparency within each primitive and reconstructs plane-conditioned geometry, leading to more accurate cross-sectional appearance across different anatomical structures.\looseness=-1\\
\textbf{Qualitative results.}\quad
We visually compare GeoTexGS with ClipGS under multiple clipping-plane positions. 
\begin{table}[t]
\caption{Effect of the dynamic primitive selection ratio $\tau$ on the
    \textit{Liver \& Kidney} scene.}
    \centering
    \fullwidthtab{4}{%
    \begin{tabular}{c|ccc}
        \toprule
        $\tau$ & PSNR $\uparrow$ & SSIM $\uparrow$ & LPIPS $\downarrow$ \\
        \midrule
        0.00 & \underline{37.711} & 0.97217 & 0.0522 \\
        0.05 & 37.701 & \textbf{0.97264} & \textbf{0.0517} \\
        0.10 & 37.672 & \underline{0.97255} & \textbf{0.0517} \\
        0.20 & \textbf{37.820} & 0.97200 & \underline{0.0520} \\
        0.40 & 37.239 & 0.97093 & 0.0540 \\
        0.70 & 37.343 & 0.97209 & 0.0524 \\
        1.00 & 37.061 & 0.97198 & 0.0523 \\
        \bottomrule
    \end{tabular}}
    
    \label{tab:tau_ablation}
\end{table}
ClipGS generally recovers the global anatomical shape but tends to produce over-smoothed internal textures and blurred cut boundaries. These artifacts are especially visible in the fine tissue patterns of \textit{Liver \& Kidney} and the thin, high-contrast structures of \textit{Skull}. GeoTexGS produces sharper clipping contours and preserves substantially more local anatomical detail. Its renderings remain closer to the ground truth as the clipping plane moves, including regions that are newly exposed by the plane. The explicit RGB textures improve fine appearance reconstruction, while the alpha textures provide greater flexibility in representing non-elliptical silhouettes and sharp cut boundaries. Together with plane-aware reconstruction, these components reduce the appearance discontinuities commonly observed around moving clipping surfaces. The qualitative comparisons across plane positions are shown in Figure~\ref{fig:qualitative}.\\
\textbf{Temporal consistency.}\quad
We evaluate temporal consistency across all five scenes under continuous clipping-plane motion. The temporal error in Eq.~\ref{eq:temporal_error} measures how closely frame-to-frame changes in the rendered images match those in the ground truth. GeoTexGS achieves a temporal error of 0.517\%, compared with 0.587\% for ClipGS, a relative reduction of 11.9\%. This lower error indicates that GeoTexGS more faithfully reproduces changes in appearance as the clipping plane moves.

\subsection{Ablation Study}
\begin{table}[t]
\caption{Effect of the training set size on the rendering performance of ClipGS and GeoTexGS on the \textit{Liver \& Kidney} scene. Both methods are trained using identical uniformly sampled subsets and evaluated under the same settings.}
\centering

\fullwidthtab{5}{%
\begin{tabular}{c|l|ccc}
\toprule
\# Images & Method
& PSNR $\uparrow$
& SSIM $\uparrow$
& LPIPS $\downarrow$ \\
\midrule

\multirow{2}{*}{500 (50\%)}
& ClipGS    & 35.194 & 0.961 & 0.074 \\
& \textbf{Ours} & 36.552 &	0.967 &	0.058 \\
\midrule

\multirow{2}{*}{650 (65\%)}
& ClipGS    & 35.550 & 0.962 & 0.073 \\
& \textbf{Ours} & 37.190 &	0.970 &	0.054 \\
\midrule

\multirow{2}{*}{800 (80\%)}
& ClipGS    & 35.650 &	0.962 &	0.073 \\
& \textbf{Ours} & 37.263 & 0.970 & 0.054 \\
\midrule

\multirow{2}{*}{900 (90\%)}
& ClipGS    & 35.720 & 0.963 & 0.073 \\
& \textbf{Ours} & 37.526 & 0.972 & 0.053 \\
\midrule

\multirow{2}{*}{1000 (100\%)}
& ClipGS    & 35.743 & 0.963 & 0.072 \\
& \textbf{Ours} & 37.823 & 0.972 & 0.052 \\
\bottomrule
\end{tabular}}

\label{tab:training_size_ablation}
\end{table}

\begin{figure}[t]
\centering
\includegraphics[width=0.99\columnwidth]{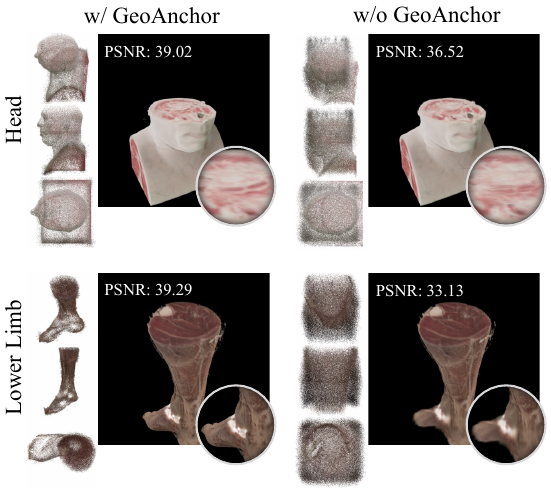}
\caption{Effect of Geometric Anchoring on the \textit{Head} and \textit{Lower Limb} scenes. The left side of each result visualizes the Gaussian point cloud obtained after training, while the right side shows a rendered view with a zoomed-in region. Compared with training without GeoAnchor, GeoAnchor produces a more compact and anatomically structured Gaussian distribution, leading to sharper local details and improved rendering quality. The reported PSNR is evaluated over the entire test set of each scene.}
\label{fig:vis}
\end{figure}

We conduct an ablation study to isolate the contributions of our core architectural components. As shown in Table~\ref{tab:ablation}, removing Tex-Primitives leads to a clear degradation across all metrics, demonstrating that explicit RGB and alpha maps are essential for capturing high-frequency anatomical appearance on exposed cross-sections. Disabling the Geometric Anchoring (GeoAnchor) similarly degrades performance. Figure~\ref{fig:vis} illustrates the effectiveness of our Geometric Anchoring scheme. We observe that without it, jointly optimizing geometry and textures from scratch causes many primitives to become nearly transparent or exhibit uniformly dark appearances. This behavior increases representation redundancy and reduces the effectiveness of texture optimization due to inaccurate spatial initialization. Moreover, omitting the plane-aware adjustment ($\mathrm{MLP}_{geo}$) destabilizes structures under clipping-plane changes, while removing Selective Texture Adaptation ($\mathrm{MLP}_{tex}$) lowers appearance consistency near moving cut boundaries and newly exposed internal surfaces.\\
\textbf{Effect of the dynamic primitive selection ratio.}\quad
Table~\ref{tab:tau_ablation} analyzes the influence of the dynamic primitive selection ratio $\tau$, which determines the fraction of visible primitives whose textures are adapted by $\mathrm{MLP}_{tex}$. Overall, selecting a moderate subset performs better than adapting either none or all primitives, suggesting that selective updates concentrate model capacity on regions most affected by clipping-plane motion while avoiding unnecessary texture changes in stable areas. The results reveal a trade-off among the three metrics: $\tau=0.2$ achieves the highest PSNR, whereas $\tau=0.05$ yields the highest SSIM and $\tau\in\{0.05,0.10\}$ attains the lowest LPIPS. We therefore use $\tau=0.2$ in the remaining experiments, as it provides the best PSNR while maintaining comparable SSIM and LPIPS.\\
\textbf{Effect of Training Set Size.}\quad
We investigate the robustness of GeoTexGS to reduced training supervision on the \textit{Liver \& Kidney} scene, whose full training set contains 1,000 images. We construct training subsets containing 50\%, 65\%, 80\%, 90\%, and 100\% of the original images through uniform sampling. For a fair comparison, GeoTexGS and ClipGS are trained using identical subsets and evaluated under the same test protocol. As shown in Table~\ref{tab:training_size_ablation}, both methods benefit from additional training images, while GeoTexGS consistently outperforms ClipGS across all subset sizes. Notably, with only 500 training images, GeoTexGS achieves 36.552 dB PSNR, 0.967 SSIM, and 0.058 LPIPS, already surpassing ClipGS trained on the complete 1,000-image set. Increasing the training set from 500 to 1,000 images further improves GeoTexGS from 36.552 to 37.823 dB in PSNR. 
\begin{table}[t]
\centering
\caption{Comparison with texture-augmented ClipGS on two medical scenes. P, S, and L denote PSNR (dB), SSIM, and LPIPS, respectively.}
\label{tab:clipgs_tex}
\fullwidthtab{7}{%
\begin{tabular}{l *{2}{ccc}}
\toprule
\multirow{2}{*}{Method} & \multicolumn{3}{c}{Liver \& Kidney} & \multicolumn{3}{c}{Lower Limb} \\
\cmidrule(lr){2-4} \cmidrule(lr){5-7}
& P$\uparrow$ & S$\uparrow$ & L$\downarrow$
& P$\uparrow$ & S$\uparrow$ & L$\downarrow$ \\
\midrule
ClipGS & 35.74 & .963 & .072 & 38.19 & .979 & .052 \\
ClipGS+Tex & 35.39 & .963 & .067 & 34.15 & .968 & .062 \\
\textbf{GeoTexGS} & \textbf{37.82} & \textbf{.972} & \textbf{.052}
& \textbf{39.29} & \textbf{.983} & \textbf{.040} \\
\bottomrule
\end{tabular}}
\end{table}

These results demonstrate that GeoTexGS remains effective under limited supervision and can learn detailed cross-sectional appearance from relatively sparse training observations.\\
\textbf{Comparison with Texture-Augmented ClipGS.}\quad
To test whether adding explicit textures to ClipGS alone accounts for the gains, we evaluate a texture-augmented variant (ClipGS+Tex) under the same protocol on two scenes.
As shown in Table~\ref{tab:clipgs_tex}, adding textures to ClipGS reduces LPIPS from 0.072 to 0.067 on \textit{Liver \& Kidney} but lowers PSNR by 0.35~dB. On \textit{Lower Limb}, all three metrics deteriorate, with PSNR dropping by 4.04~dB.
GeoTexGS outperforms ClipGS+Tex on all three metrics in both scenes, with PSNR gains of 2.43 and 5.14~dB, respectively. This suggests that textures alone do not explain the gains.

\section{Conclusion} \label{sec:conclusion}
We presented GeoTexGS, a geometry-anchored textured Gaussian framework for cinematic medical visualization. By introducing Tex-Primitives equipped with learnable RGB and alpha maps, GeoTexGS improves the representation of high-frequency anatomical details and sharp boundaries at clipping-induced cross-sections. Our decoupled Geometric Anchoring strategy further stabilizes texture optimization by transferring pretrained volumetric Gaussian geometry to planar Tex-Primitives. In addition, plane-aware reconstruction adjusts the geometry of visible primitives as the clipping plane moves. Selective texture adaptation updates only the most affected primitives to preserve fine details on newly exposed structures. Extensive experiments on five cinematic medical scenes demonstrate that GeoTexGS consistently outperforms the evaluated dynamic 3DGS methods in rendering fidelity and structural preservation. Compared with ClipGS, GeoTexGS improves mean PSNR from 36.63 to 38.10~dB and SSIM from 0.974 to 0.979, while reducing LPIPS from 0.063 to 0.048.\\
\noindent\textit{Limitations and future work.}\quad GeoTexGS requires 75 minutes of training per scene and renders at 35.33 FPS, compared with 28 minutes and 79.33 FPS for ClipGS. Our experiments also assume a fixed clipping-plane normal. Although GeoTexGS produces sharp clipping boundaries, the benchmark lacks reference surfaces for directly assessing the geometric accuracy of reconstructed cross-sections.
We plan to sample camera viewpoints, clipping-plane positions, and orientations jointly, prioritizing views that reveal new anatomical structures while reducing redundant supervision. For example, we could sample densely near thin vessels and sparsely where adjacent cuts reveal similar anatomy. To support continuous translation and rotation of the clipping plane, we will condition geometry and texture updates on both its offset and normal. To assess geometric accuracy, we plan to intersect the clipping plane with reference anatomical surfaces and measure the distance between the resulting contours and the rendered boundaries. We will also explore texture compression and more efficient rasterization to reduce the cost of updating and rendering textures during interactive clipping.

\section*{Acknowledgments}
\begin{samepage}
The work described in this paper was supported by the Research Grants Council of the Hong Kong Special Administrative Region, China, under Project T45-401/22-N; and in part by The Chinese University of Hong Kong, under Projects 4055212, 4055299, and 6907743.\par
\end{samepage}

\bibliography{aaai2027}


\end{document}